\pdfoutput=1
\documentclass[11pt]{article}

\usepackage{amsmath}
\usepackage{amssymb}

\usepackage[preprint]{acl}

\usepackage{booktabs}
\usepackage{multirow}
\usepackage{tabularx}

\usepackage{times}
\usepackage{latexsym}
\usepackage[T1]{fontenc}
\usepackage[utf8]{inputenc}
\usepackage{microtype}
\usepackage{inconsolata}
\usepackage{graphicx}

\title{AHA: Multi-agent Adversarial Hypothesis Audit\\ for AI-Generated Text Detection}

\author{
  \textbf{Kailin Huang\textsuperscript{1}}\thanks{Equal contribution.},
  \ \textbf{Junxi Wu\textsuperscript{2,3}}\footnote[1]{},
  \ \textbf{Bin Chen\textsuperscript{4}}\thanks{Corresponding author.},
  \ \textbf{Hao Wu\textsuperscript{3,5}},
  \ \textbf{Shu-Tao Xia\textsuperscript{3}}
\\
  \ \textsuperscript{1}Wuhan University,
  \ \textsuperscript{2}Nankai University,
  \ \textsuperscript{3}Tsinghua University,
\\
  \textsuperscript{4}Harbin Institute of Technology, Shenzhen,
  \textsuperscript{5}Shannon InfoTech
\\
\texttt{kailin\_huang@whu.edu.cn}
}

\begin{document}
\maketitle

\begin{abstract}
The rapid development of large language models (LLMs) has raised widespread concerns about their potential misuse, making reliable discrimination between AI-generated and human-written text a pressing challenge.
Existing methods output only a classification label, lacking user-friendly explanations and failing to leverage the reasoning capabilities of LLMs.
LLM-as-a-Judge approaches deliver promising results, but they suffer from unstable reasoning and inherent model biases.
To address these limitations, we propose the \textit{Adversarial Hypothesis Audit (AHA)} framework, which formulates AI-generated text detection as a hypothesis audit process. Through a structured audit pipeline comprising the Initial Judge, the Challenger, the Defender, and the Auditor, AHA can uncover and mitigate biases in the initial judgment, achieving robust detection with both reasoning and interpretability.
Extensive experiments demonstrate that AHA achieves state-of-the-art performance, with an average relative improvement of 15.77\% in accuracy across four benchmarks compared to the strongest prior baseline.
We further conduct detailed analyses, including assessments of AHA's reasoning quality and error-correction capability. Empirically, AHA rectifies 46.94\% of erroneous initial judgments while preserving 94.66\% of correct predictions, verifying its dynamic error-correction capacity. Our code is available at \url{https://github.com/kalinplus/AHA}.

\end{abstract}

\section{Introduction}

As large language models (LLMs) advance at an unprecedented pace, their text generation capabilities have improved markedly, enabling them to solve a wide range of real-world tasks. 
Meanwhile, this progress also introduces growing concerns regarding academic dishonesty and the spread of misinformation~\citep{opdahl2023trustworthy}, rendering reliable discrimination between AI-generated and human-written text an urgent challenge.

Existing methods, including unsupervised~\citep{bao2024fast,hans2024binoculars} and supervised approaches~\citep{chen2025imbd,lee2024remodetect}, essentially capture the statistical correlations within the texts. Though these methods perform well under specific distributions, they only output classification labels~\citep{wu2025moses}. 
Their predictions provide neither supporting evidence nor verbalized rationales, leaving users unable to trace the logic behind each verdict. Moreover, these methods fail to exploit the reasoning capabilities of LLMs.

In contrast, LLM-as-a-Judge methods leverage the knowledge acquired during training to make judgments~\citep{zheng2023llmasjudging}. Such methods can generate human-readable justifications and attain competitive detection performance. Nevertheless, relying solely on the judgment of LLMs also introduces risks, as models often show unstable reasoning quality or inherent biases.
Several recent works have explored multi-agent approaches~\citep{li2025agentx,wang2025camf}. However, these frameworks share a common paradigm: agents revise and align their conclusions within a fixed prior, such as predefined feature dimensions or manually crafted guidelines. 
Owing to LLMs' intrinsic output consistency and systematic biases~\citep{laban2025llmsgetlost}, mistakes made in early analysis will propagate through the fixed analytical framework. Such errors may remain unresolved or even be amplified when agent outputs are aggregated. 
As a result, these methods lack an explicit mechanism to directly question and correct the initial judgment.

\begin{figure*}[t]
    \centering
    \includegraphics[width=0.94\textwidth]{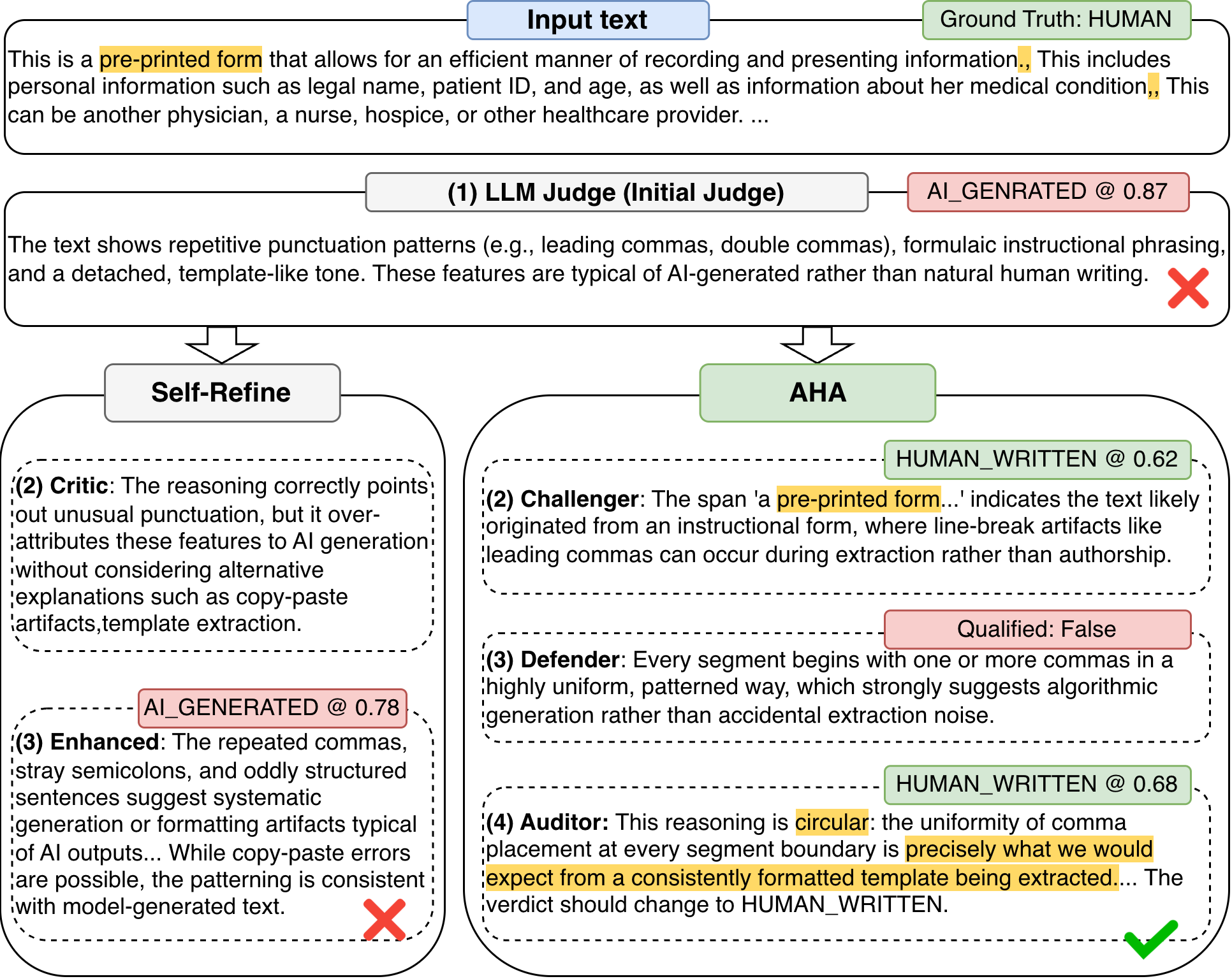}
    \caption{The AHA framework consists of the Initial Judge, the Challenger, the Defender, and the Auditor. \texttt{LABEL @ confidence} indicates the verdict and corresponding confidence score produced by each agent. The Defender's \texttt{Qualified: False} is an output provided to the Auditor. Yellow highlights denote citations of the input text or key argumentative steps.}
    \label{fig:case_study}
\end{figure*}

To address these issues, we propose \textit{Adversarial Hypothesis Audit (AHA)}.
Inspired by multi-agent frameworks that introduce adversarial perspectives to improve reasoning reliability~\citep{du2023improve}, AHA reformulates AI-generated text detection as a hypothesis audit process, challenges the initial judgment, and forces the model to re-examine and revise its stance through contention.

As illustrated in Figure~\ref{fig:case_study}, the workflow consists of four sequential stages. 
First, the Initial Judge provides a judgment after analyzing the text under evaluation. 
Then, the Challenger critiques this judgment to expose potential logical flaws.
Next, the Defender collects rebutting evidence to counter the Challenger's viewpoints and defend the original conclusion.
Finally, the Auditor reviews the full process, determining whether sufficient evidence and arguments warrant upholding or overturning the preliminary judgment.
These mechanisms allow biases in the initial judgment to be uncovered and rectified across the pipeline. AHA therefore achieves better detection performance while harnessing the reasoning capabilities of LLMs to produce user-friendly explanations.

\vspace{0.5em}
Our main contributions are as follows:
\begin{itemize}
    \item We propose AHA, a multi-agent framework that formulates AI-generated text detection as a hypothesis audit process. Through a structured audit pipeline comprising the Initial Judge, the Challenger, the Defender, and the Auditor, AHA can uncover and mitigate biases in the initial judgment, achieving robust detection with reasoning.
    \item We conduct a systematic analysis covering LLM-based methods. We identify the high-precision, low-recall bias inherent to current LLM-based detectors and provide insights for designing audit-style multi-agent frameworks.
    \item Extensive experiments on four benchmarks demonstrate that AHA consistently outperforms existing methods, achieving average relative improvements of 15.77\% in accuracy and 22.72\% in F1. Additional ablation and analysis experiments, including an evaluation of reasoning quality, validate the effectiveness of our design in enhancing both detection performance and the explainability of outputs.
\end{itemize}

\section{Related Work}\label{2_related_works}

\subsection{AI-generated Text Detection}

Existing detection methods fall into unsupervised and supervised categories. Unsupervised methods derive statistics from the model output distribution, thus offering good generalization. Early efforts adopt simple signals such as entropy, log-rank, and log-probability~\citep{gehrmann2019gltr, ippolito2020entropy, su2023detectllm}. Raidar~\citep{mao2024raidar} prompts a model to rewrite the text and measures the edit distance, and DNA-DetectLLM~\citep{zhu2025dna} realizes this regeneration idea through a mutation-repair scheme. Perturbation-based detectors such as DetectGPT~\citep{mitchell2023detectgpt} and Fast-DetectGPT~\citep{bao2024fast} measure probability shifts under perturbation, and LAPD~\citep{wu2026lapd} contrasts base and aligned models for robust detection.

Supervised methods train or fine-tune classifiers on annotated data. Early work targeted specific generators~\citep{solaiman2019release}. Later approaches include ImBD~\citep{chen2025imbd}, which optimizes for machine stylistic preference, and methods that cast detection as outlier detection~\citep{zeng2026humanoutliers}. These methods achieve strong performance under matched distributions but degrade on text from unseen generators or domains~\citep{wu2024detectrl}. A shared limitation of these approaches is that they reduce detection to binary classification without engaging the reasoning capabilities of LLMs. AHA instead reframes detection as reasoning-grounded hypothesis auditing, producing interpretable judgments.

\subsection{Multi-Agent Systems}
Single-agent methods such as ReAct~\citep{yao2023react}, Chain-of-Thought~\citep{wei2022cot}, and Self-Refine~\citep{madaan2023selfrefine} enhance task performance by augmenting the reasoning and interaction capabilities of LLMs. However, their feedback loop originates from the model itself. Without an external perspective, errors in the initial reasoning tend to be reinforced. Multi-agent collaboration introduces such perspectives, with Multi-Agent Debate (MAD) being the most representative paradigm. \citet{du2023improve} show that multi-round debate among LLMs improves reasoning quality, and \citet{liang2024encouraging} demonstrate that disagreement among agents stimulates divergent thinking. This debate-based paradigm has also been extended to misinformation detection, where detection is formulated as courtroom-style structured debate~\citep{han2025d2d,liu2025truth}.

The application of multi-agent approaches to AI-generated text detection remains limited, with CAMF~\citep{wang2025camf} and Agent-X~\citep{li2025agentx} as early attempts: the former employs multiple agents to extract textual features and examine their cross-profile consistency, while the latter relies on rule-guided expert networks with confidence-weighted voting. In both methods, agent interactions do not directly target the judgment, so biases formed in the initial analysis can be neither rectified nor tracked. AHA adopts a dynamic hypothesis auditing mechanism, assigning agents the roles of hypothesis proposer and challenger to cross-validate during the process.

\section{Method}\label{3_method}

In this section, we describe the workflow of AHA, which formulates AI-generated text detection as a structured adversarial audit process involving four roles:
the Initial Judge that produces a preliminary verdict,
the Challenger that attacks the initial judgment and proposes an alternative assessment,
the Defender that rebuts the challenges while responding to valid concerns,
and the Auditor that adjudicates based on the complete audit record.
Full prompts are provided in Appendix~\ref{sec:prompt_archive}.

\subsection{Initial Judge}

The Initial Judge $J$ is the entry point of the audit pipeline.
It acts as an AI-generated text detection expert, grounding its reasoning in observable features of the input text $x$.
Following this analysis, the Initial Judge $J$ produces a structured output:
\begin{equation}\label{eq:judge}
\mathcal{O}_J = J(x) = (y_J, c_J, r_J),
\end{equation}
where $y_J$ is a binary verdict of either \texttt{human\_written} or \texttt{ai\_generated}, $c_J \in [0, 1]$ is a confidence score, and $r_J$ is a detailed reasoning chain citing specific textual features that support the verdict.
The output $\mathcal{O}_J$ serves as the hypothesis to be audited in subsequent stages. 
By requiring the Initial Judge to provide specific textual evidence, AHA ensures the initial judgment makes a concrete, falsifiable claim instead of a vague intuition. The structured output format also makes the reasoning chain explicit and traceable.

\subsection{Challenger and Defender}

\subsubsection{Challenger.}
The Challenger $C$ receives the text $x$ alongside the Initial Judge's output $\mathcal{O}_J$, conducts an adversarial attack on the initial judgment, and generates an alternative assessment grounded in textual evidence overlooked or misinterpreted by the Initial Judge.
Formally, the Challenger $C$ takes $(x, \mathcal{O}_J)$ as input and produces the output $\mathcal{O}_C$:
\begin{equation}\label{eq:challenger}
\mathcal{O}_C = C(x, \mathcal{O}_J) = (y_C, c_C, r_C),
\end{equation}
where $y_C$ is a target verdict opposing the Initial Judge, $c_C \in [0, 1]$ is a confidence score, and $r_C$ is a detailed challenge containing the alternative evaluation.

While this alternative assessment provided by the Challenger offers valuable insights, relying only on it is not enough to yield reliable auditing outcomes. If the challenges raised by the Challenger remain unaddressed, the downstream Auditor is likely to favor the alternative explanation. Furthermore, some of these challenges can be leveraged to refine the Initial Judge's reasoning.

\subsubsection{Defender.}
The Defender $D$ addresses this limitation by taking the outputs from the Initial Judge and the Challenger to defend the initial conclusion.
Instead of fully rejecting the Challenger's critique, it rebuts unreasonable challenges with textual evidence while accepting legitimate logical flaws. Based on this, the Defender explicitly determines whether the original verdict still holds or requires qualification. If material revision is required, it provides a revised verdict with a corresponding confidence score.
It takes $(x, \mathcal{O}_J, \mathcal{O}_C)$ as input and outputs $\mathcal{O}_D$:
\begin{equation}\label{eq:defender}
\mathcal{O}_D = D(x, \mathcal{O}_J, \mathcal{O}_C) = (q_D, y_D, c_D, r_D),
\end{equation}
where $q_D \in \{\text{False},\, \text{True}\}$ is a qualified flag indicating whether the verdict requires substantial revision, $y_D$ is a revised verdict set when $q_D = \text{True}$, with a confidence score $c_D \in [0, 1]$, and $r_D$ is the Defender's response to the Challenger.
The combination of $q_D = \text{True}$ and $y_D \neq \text{null}$ functions as a strong signal, indicating that the Initial Judge's verdict requires material revision.
This progressive structure provides the downstream Auditor with richer signals than simply rejecting the Challenger. The encoded information covers two dimensions: whether the initial judgment withstands cross-examination and the potential uncertainties and logical flaws revealed during the adversarial audit.

\subsection{Auditor}

The Auditor $A$ acts as the ultimate adjudicator of the entire audit pipeline.
It receives the complete audit record $(x, \mathcal{O}_J, \mathcal{O}_C, \mathcal{O}_D)$ and outputs $\mathcal{O}_A$, a final verdict with a confidence score and a detailed reasoning chain.
{\thinmuskip=2mu \medmuskip=3mu \thickmuskip=4mu
\begin{equation}\label{eq:auditor}
\mathcal{O}_A = A(x, \mathcal{O}_J, \mathcal{O}_C, \mathcal{O}_D) = (y_A, c_A, r_A),
\end{equation}}
where $y_A$ is the final verdict of either \texttt{human\_written} or \texttt{ai\_generated}, $c_A \in [0, 1]$ is a confidence score, and $r_A$ is a detailed reasoning chain.

Its auditing procedure follows a four-step reasoning chain.
First, the Auditor independently identifies diagnostic features by examining the original text.
Second, it treats the Initial Judge's verdict as a hypothesis to be tested, and evaluates the Challenger's attacks, assessing whether the identified weaknesses are substantive or superficial.
Third, it reviews the Defender's response. It pays attention to $q_D = \text{True}$, which indicates that the adversarial procedure reveals real ambiguities within the Initial Judge's reasoning.
Fourth, it synthesizes the arguments from all parties to reach a final verdict and provide a detailed reasoning chain.

This design ensures that the Auditor takes the original text as its evidential anchor while systematically incorporating the arguments from all prior agents.
The resulting audit trail offers users a transparent, step-by-step account of how the final verdict is reached, bridging the interpretability gap present in existing detection methods.

\section{Experiments}

\subsection{Settings}

\begin{table*}[t]
\centering
\small
\setlength{\tabcolsep}{0pt}
\renewcommand{\arraystretch}{1.1}
\begin{tabular*}{\textwidth}{@{\extracolsep{\fill}}l cc cc cc cc cc}
\toprule
\multicolumn{1}{c}{\multirow{2}{*}{Method}} & \multicolumn{2}{c}{M4} & \multicolumn{2}{c}{RAID} & \multicolumn{2}{c}{DetectRL} & \multicolumn{2}{c}{C-ReD} & \multicolumn{2}{c}{Avg.} \\
\cmidrule(lr){2-3}\cmidrule(lr){4-5}\cmidrule(lr){6-7}\cmidrule(lr){8-9}\cmidrule(lr){10-11}
 & Acc. & F1 & Acc. & F1 & Acc. & F1 & Acc. & F1 & Acc. & F1 \\
\midrule
Fast-DetectGPT & 73.67 & 70.41 & 73.67 & 72.28 & 84.33 & 82.91 & 69.00 & 60.09 & 75.17 & 71.42 \\
Lastde         & 71.67 & 64.73 & 72.00 & 68.18 & 76.00 & 69.23 & 65.33 & 69.05 & 71.25 & 67.80 \\
Binoculars     & 78.00 & 75.00 & 73.67 & 73.22 & 82.33 & 82.39 & 72.33 & 63.44 & 76.58 & 73.51 \\
DNA-DetectLLM  & 76.67 & 71.77 & 76.33 & 73.00 & 88.33 & 88.14 & 60.33 & 34.97 & 75.42 & 66.97 \\
\midrule
OpenAI-D       & 64.67 & 65.58 & 67.33 & 70.30 & 72.67 & 66.12 & 55.00 & 62.18 & 64.92 & 66.05 \\
ImBD           & 68.33 & 66.90 & 67.33 & 62.88 & 81.33 & 77.60 & 65.00 & 63.41 & 70.50 & 67.70 \\
ReMoDetect     & 68.67 & 62.70 & 60.33 & 48.48 & 84.00 & 83.67 & 50.00 &  0.00 & 65.75 & 48.71 \\
\midrule
LLM-Judge      & 80.67 & 78.52 & 79.67 & 78.14 & 87.33 & 86.43 & 82.67 & 79.20 & 82.59 & 80.57 \\
CoT            & 80.00 & 75.00 & 78.67 & 73.77 & 86.33 & 84.53 & 75.00 & 66.67 & 80.00 & 74.99 \\
Self-Refine    & 82.67 & 80.60 & 81.00 & 79.72 & 84.33 & 82.91 & 74.33 & 68.60 & 80.58 & 77.96 \\
Self-Consistency & 81.67 & 78.60 & 80.33 & 77.22 & 87.33 & 85.93 & 85.00 & 82.89 & 83.58 & 81.16 \\
MAD            & 80.00 & 75.81 & 81.33 & 79.26 & 86.00 & 86.09 & 84.67 & 82.58 & 83.00 & 80.94 \\
\textbf{AHA} & \textbf{84.00} & \textbf{82.35} & \textbf{82.33} & \textbf{81.27} & \textbf{88.67} & \textbf{88.59} & \textbf{89.67} & \textbf{89.56} & \textbf{86.17} & \textbf{85.44} \\
\bottomrule
\end{tabular*}
\caption{Detection results (accuracy (\%) and F1 (\%)) on four benchmarks. Best results are highlighted in \textbf{bold}.}
\label{tab:main_results}
\end{table*}

\noindent\textbf{Datasets.}
To assess detection performance under realistic scenarios, we evaluate all methods on four public benchmarks, M4~\citep{wang2024m4}, RAID~\citep{dugan2024raid}, DetectRL~\citep{wu2024detectrl}, and C-ReD~\citep{qing2026cred}. 
Each benchmark covers a diverse set of generative models and domains, from each of which we draw 300 balanced samples (1,200 in total). 
Specifically, C-ReD is a Chinese benchmark, allowing us to assess the cross-lingual performance of each method.

\noindent\textbf{Baselines.}
We compare three types of baselines:
\begin{enumerate}
  \item Unsupervised methods: Lastde~\citep{xu2025lastde}, Fast-DetectGPT~\citep{bao2024fast},  Binoculars~\citep{hans2024binoculars}, and DNA-DetectLLM~\citep{zhu2025dna}.
  \item Supervised methods: OpenAI-D~\citep{solaiman2019release}, ReMoDetect~\citep{lee2024remodetect}, and ImBD~\citep{chen2025imbd}.
  \item LLM-based detection variants: LLM-Judge~\citep{zheng2023llmasjudging}, CoT~\citep{wei2022cot}, Self-Refine~\citep{madaan2023selfrefine}, Self-Consistency~\citep{wang2023selfconsistency}, and Multi-Agent Debate (MAD)~\citep{han2025d2d}.
\end{enumerate}

\noindent\textbf{Metrics.}
We report accuracy and F1 as our primary metrics, whose definitions are given in Appendix~\ref{subsec:metrics_details}. Unsupervised and supervised methods output continuous detection scores, for which we select a single threshold that maximizes the overall accuracy on the pooled scores of the four benchmarks. LLM-based methods directly output verdicts and require no threshold.

\noindent\textbf{Implementations.}
For the LLM-based methods, we use GPT-5.1 as the backbone, set the temperature to 0.0 for all methods except Self-Consistency, and keep all remaining parameters at their default values.
For unsupervised methods, we use Falcon-7B~\citep{penedo2023falcon} as the sampling model, and Falcon-7B-Instruct~\citep{penedo2023falcon} as the scoring model.
For supervised methods, we use the checkpoints released on Hugging Face. Details of the implementations are provided in Appendix~\ref{subsec:baseline_details}.

\begin{table*}[t]
\centering
\small
\setlength{\tabcolsep}{0pt}
\renewcommand{\arraystretch}{1.1}
\begin{tabular*}{\textwidth}{@{\extracolsep{\fill}}l cc cc cc cc cc}
\toprule
\multicolumn{1}{c}{\multirow{2}{*}{Method}} & \multicolumn{2}{c}{Homoglyph} & \multicolumn{2}{c}{Paraphrase} & \multicolumn{2}{c}{\begin{tabular}[c]{@{}c@{}}Perplexity\\Misspelling\end{tabular}} & \multicolumn{2}{c}{Zero-Width} & \multicolumn{2}{c}{Avg.} \\
\cmidrule(lr){2-3}\cmidrule(lr){4-5}\cmidrule(lr){6-7}\cmidrule(lr){8-9}\cmidrule(lr){10-11}
 & Acc. & F1 & Acc. & F1 & Acc. & F1 & Acc. & F1 & Acc. & F1 \\
\midrule
Fast-DetectGPT & 65.00 & 55.70 & 72.00 & 69.89 & \textbf{86.50} & 85.41 & 53.00 & 67.59 & 69.13 & 69.65 \\
Lastde         & 58.50 & 57.44 & 69.50 & 69.95 & 81.50 & 81.22 & 50.00 & 66.67 & 64.88 & 68.82 \\
Binoculars     & 55.00 & 18.18 & 77.50 & 75.41 & \textbf{86.50} & \textbf{85.86} & 64.00 & 60.44 & 70.75 & 59.97 \\
DNA-DetectLLM  & 55.00 & 18.18 & 73.50 & 74.88 & 80.50 & 81.69 & 53.00 & 11.32 & 65.50 & 46.52 \\
\midrule
OpenAI-D       & 51.00 &  3.92 & 60.00 & 64.29 & 68.50 & 55.32 & 50.00 & 66.67 & 57.38 & 47.55 \\
ImBD           & 54.00 & 65.41 & 72.50 & 71.20 & 85.50 & 85.85 & 49.50 & 66.22 & 65.38 & 72.17 \\
ReMoDetect     & 50.00 &  0.00 & 61.50 & 43.80 & 74.00 & 72.92 & 50.00 &  0.00 & 58.88 & 29.18 \\
\midrule
LLM-Judge      & 81.50 & 82.63 & 74.50 & 72.13 & 78.00 & 72.15 & 78.50 & 73.62 & 78.13 & 75.13 \\
CoT            & 86.00 & 84.09 & 74.50 & 67.92 & 70.00 & 57.75 & 72.00 & 61.64 & 75.63 & 67.85 \\
Self-Refine    & 80.00 & 81.48 & 74.50 & 72.43 & 77.00 & 70.89 & 78.50 & 74.85 & 77.50 & 74.91 \\
Self-Consistency & 82.50 & 81.68 & \textbf{79.00} & 75.00 & 78.00 & 72.15 & 78.00 & 71.79 & 79.38 & 75.16 \\
MAD            & 83.00 & 82.29 & 73.00 & 70.97 & 84.00 & 82.42 & 79.50 & 76.02 & 79.88 & 77.93 \\
\textbf{AHA} & \textbf{87.00} & \textbf{85.39} & \textbf{79.00} & \textbf{78.13} & 84.00 & 81.18 & \textbf{81.50} & \textbf{78.86} & \textbf{82.88} & \textbf{80.89} \\
\bottomrule
\end{tabular*}
\caption{Robustness against four adversarial attacks (accuracy (\%) and F1 (\%)): homoglyph substitution, paraphrase, perplexity misspelling, and zero-width space insertion. Best results are highlighted in \textbf{bold}.}
\label{tab:attack_results}
\end{table*}

\subsection{Is AHA Better than Existing Methods?}

Table~\ref{tab:main_results} shows the detection results of the methods across the four benchmarks.
AHA achieves the best detection performance on all benchmarks, with average relative improvements of 15.77\% in accuracy and 22.72\% in F1 over Self-Consistency, the strongest baseline (where relative improvement is defined as $(\text{new} - \text{old}) / (1 - \text{old})$), demonstrating the effectiveness of AHA.
Specifically, on the Chinese benchmark C-ReD, both unsupervised and supervised methods suffer substantial performance drops, revealing their limited generalization. Self-Consistency and MAD also aggregate multiple LLM judgments but still trail AHA by a clear margin.
In contrast, AHA attains the best detection performance on C-ReD, achieving relative improvements of 31.13\% in accuracy and 38.98\% in F1 over Self-Consistency, demonstrating its strong cross-lingual and cross-domain generalization.

Furthermore, LLM-based methods generally outperform unsupervised and supervised methods, indicating the strong reasoning and generalization abilities of LLMs in AI-generated text detection.

\subsection{How Is AHA's Reasoning Quality?}
We assess the reasoning quality of LLM-based methods. We use DeepSeek-V4.1-Flash at temperature 0 as a judge to rate the final explanation of each LLM-based method on a 5-point scale, covering all samples from the four benchmarks.
The rating covers four dimensions: (1) \emph{Coherence}: how coherently the reasoning chains evidence and inference into the verdict; (2) \emph{Sufficiency}: whether the verdict is grounded in concrete textual features; (3) \emph{Discriminativeness}: whether the cited features genuinely distinguish AI-generated text from human-written text; (4) \emph{Decisiveness}: how firmly the reasoning reaches a verdict with confidence matching evidence strength. Detailed rubrics are provided in Appendix~\ref{sec:reasoning_eval}.

As shown in Table~\ref{tab:reasoning_quality} in Appendix~\ref{sec:reasoning_eval}, AHA attains the highest average reasoning score of 3.57, ranking first on all four dimensions.
Across methods, discriminativeness is the most difficult dimension, indicating that generic, class-agnostic justifications remain the common shortcoming of LLM-based detectors.

\subsection{Is AHA Robust to Attacks?}
\label{subsec:attack_robustness}

Table~\ref{tab:attack_results} presents the detection performance of each method under adversarial attacks.
To evaluate the robustness of each method in real-world scenarios, we select four representative types of adversarial attacks from RAID, including homoglyph substitution, paraphrase, perplexity misspelling, and zero-width space insertion, with 200 balanced samples randomly drawn from each.
AHA obtains the highest average accuracy and F1 of 82.88\% and 80.89\%. This result demonstrates its robustness across diverse adversarial attacks.

\subsection{How Do Auditing Components Benefit AHA?}

\begin{figure}[t]
    \centering
    \includegraphics[width=0.95\columnwidth]{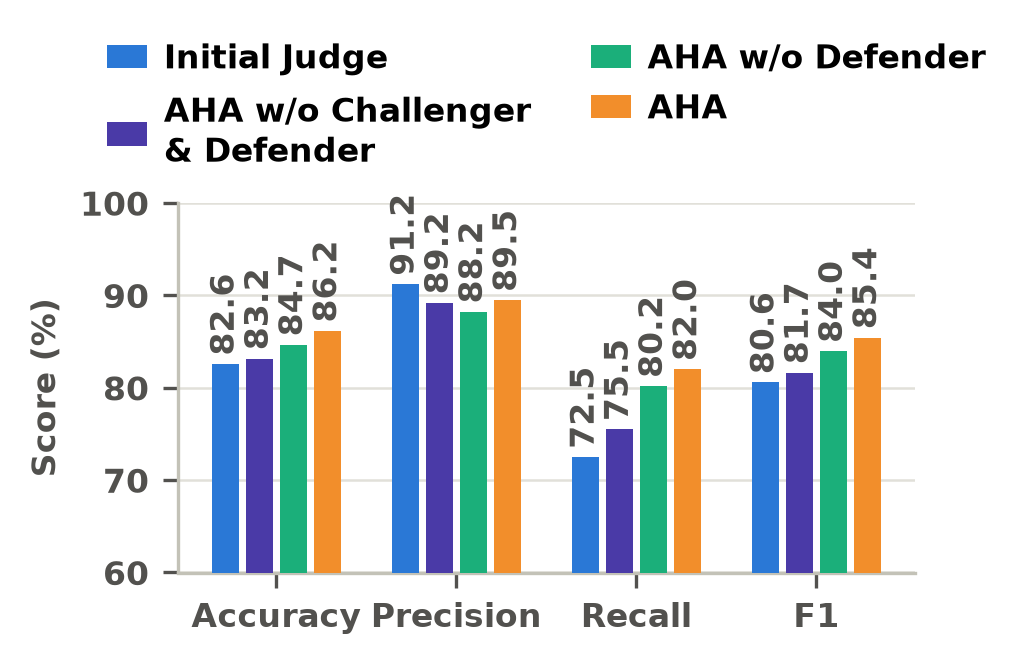}
    \caption{Ablation of AHA's auditing components. The performance is averaged over four benchmarks.}
    \label{fig:abla}
\end{figure}

We compare four configurations averaged over the four benchmarks: the Initial Judge alone, AHA without the Challenger and the Defender, AHA without the Defender, and the full AHA.
As shown in Figure~\ref{fig:abla}, adding the Auditor brings the first gain by re-examining the judgment, the Challenger then contributes a larger improvement by supplying counter-evidence, and the Defender completes the pipeline by guarding correct verdicts against incorrect overturns.

\section{Analysis}

\subsection{How Does AHA Revise the Initial Judgment?}
\label{sec:revise}

Let $N_{X\to Y}$ denote the number of samples whose Initial Judge decision is $X$ and whose final AHA decision is $Y$, with $X,Y\in\{C,W\}$ (correct/wrong), and $N$ the total number of samples. We measure the revision with four quantities:
\begingroup
\allowdisplaybreaks
\begin{align*}
\text{Correction} &= \frac{N_{W\to C}}{N_{W\to C}+N_{W\to W}}, \\
\text{Preservation} &= \frac{N_{C\to C}}{N_{C\to C}+N_{C\to W}}, \\
\text{Revision Precision} &= \frac{N_{W\to C}}{N_{W\to C}+N_{C\to W}}, \\
\text{Revision Coverage} &= \frac{N_{W\to C}+N_{C\to W}}{N}.
\end{align*}
\endgroup
That is, \emph{Correction} and \emph{Preservation} measure the share of the Initial Judge's errors that AHA corrects and the share of its correct calls that AHA retains, while \emph{Revision Precision} is the accuracy among the calls AHA overturns and \emph{Revision Coverage} is the overall share of calls it overturns.
As depicted in Table~\ref{tab:revision_full}, AHA corrects 46.94\% of the Initial Judge's errors on average while preserving 94.66\% of its correct decisions, showing that AHA selectively repairs erroneous judgments with limited disruption to correct ones. The combination of high \emph{Revision Precision} and low \emph{Revision Coverage} indicates the same tendency.
This result demonstrates the effectiveness of AHA's dynamic error-correction mechanism.

\begin{table*}[t]
\centering
\setlength{\tabcolsep}{6pt}
\renewcommand{\arraystretch}{1.1}
\begin{tabular}{l cccc}
\toprule
Benchmark & Correction $\uparrow$ & Preservation $\uparrow$ & Revision Precision $\uparrow$ & Revision Coverage \\
\midrule
M4       & 41.38 & 94.21 & 63.16 & 12.67 \\
RAID     & 27.87 & 96.23 & 65.38 &  8.67 \\
DetectRL & 47.37 & 94.66 & 56.25 & 10.67 \\
C-ReD    & 71.15 & 93.55 & 69.81 & 17.67 \\
Avg. & 46.94 & 94.66 & 63.65 & 12.42 \\
\bottomrule
\end{tabular}
\caption{Full revision analysis of AHA across four benchmarks (\%). \emph{Correction}, \emph{Preservation}, \emph{Revision Precision}, 
and \emph{Revision Coverage} are defined in Section~\ref{sec:revise}.}
\label{tab:revision_full}
\end{table*}

\subsection{How Does Model Choice for the Initial Judge and Auditor Affect AHA?}

\begin{table}[t]
\centering
\setlength{\tabcolsep}{3pt}
\small
\renewcommand{\arraystretch}{1.1}
\begin{tabular}{cccc}
\toprule
\multicolumn{2}{c}{Model} & \multirow{2}{*}{Acc.} & \multirow{2}{*}{F1} \\
\cmidrule(lr){1-2}
Initial Judge & Auditor & & \\
\midrule
GPT-5.1           & GPT-5.1           & 84.00 & 82.35 \\
\midrule
GPT-4.1-mini      & GPT-5.1           & 78.00 & 76.43 \\
GPT-5.4           & GPT-5.1           & 90.67 & 90.41 \\
Claude-Sonnet-4.5 & GPT-5.1           & 89.33 & 88.15 \\
\midrule
GPT-5.1           & GPT-4.1-mini      & 84.67 & 83.09 \\
GPT-5.1           & GPT-5.4           & 85.67 & 84.13 \\
GPT-5.1           & Claude-Sonnet-4.5 & 87.00 & 85.92 \\
\bottomrule
\end{tabular}
\caption{Ablation of model choice for the Initial Judge and the Auditor on M4.}
\label{tab:model_choice_ablation}
\end{table}

Table~\ref{tab:model_choice_ablation} shows the results of replacing the model for either the Initial Judge or the Auditor on the M4 benchmark, with the Challenger and the Defender kept fixed as GPT-5.1.
Comparing the results of using different models as the Initial Judge, we find that using GPT-4.1-mini leads to a decline in detection performance compared to GPT-5.1, while using the other two models results in improvements. 
This indicates that AHA requires a certain level of model capability for the Initial Judge; employing a weaker model can degrade overall detection performance. This aligns with our expectation that the Initial Judge should provide a strong baseline, upon which AHA can further improve.
In contrast, replacing the Auditor with other models leads to slight improvements in overall performance, suggesting that the Auditor may not be sensitive to model capability, as the model has already aggregated sufficient evidence to make a judgment.

\subsection{How Well Does AHA Transfer to Open-Source Models?}

\begin{figure}[t]
    \centering
    \includegraphics[width=0.95\columnwidth]{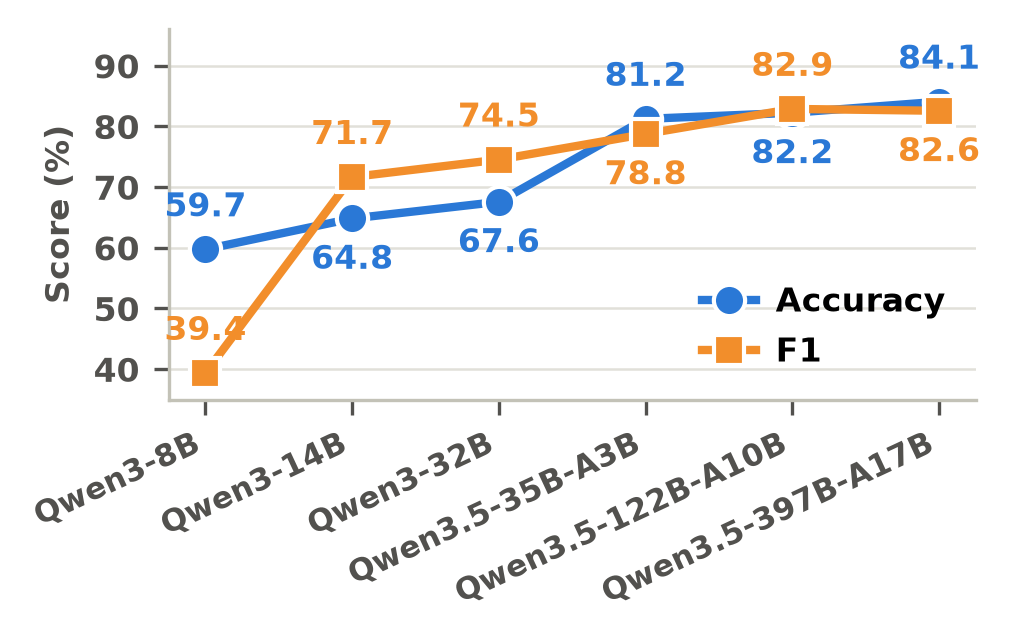}
    \caption{AHA's transferability to open-source models. The metrics are averaged over all four benchmarks.}
    \label{fig:scaling_curve}
\end{figure}

We measure the transferability of AHA to open-source models across the four benchmarks, including three small dense models and three MoE models from the Qwen family.
As shown in Figure~\ref{fig:scaling_curve}, the detection performance of AHA improves as the model size and capability increase.
While the smallest model, Qwen3-8B, lags behind, all larger models achieve strong performance. Notably, Qwen3.5-35B-A3B achieves an accuracy of 81.2\% and an F1 of 78.8\%, approaching GPT-5.1's performance. Meanwhile, Qwen3.5-122B-A10B and Qwen3.5-397B-A17B achieve further gains, showcasing AHA's adaptability to open-source models of various sizes.

\subsection{Why Do LLM-Based Methods Exhibit High Precision but Low Recall?}
\label{sec:pr_analysis}
\begin{table}[t]
\centering
\setlength{\tabcolsep}{8pt}
\renewcommand{\arraystretch}{1.1}
\begin{tabular}{l cc}
\toprule
Method & Precision & Recall \\
\midrule
LLM-Judge           & 91.23 & 72.50 \\
CoT        & 98.28 & 61.17 \\
Self-Refine         & 89.61 & 69.50 \\
Self-Consistency    & 94.82 & 71.00 \\
MAD                 & 91.56 & 73.34 \\
\textbf{AHA} & 89.49 & 82.00 \\
\bottomrule
\end{tabular}
\caption{Average precision and recall (\%) of LLM-based methods across four benchmarks.}
\label{tab:pr_comparison}
\end{table}

Table~\ref{tab:pr_comparison} demonstrates that LLM-based methods exhibit a trend of high precision but low recall. The same trend holds on each individual benchmark (see Appendix~\ref{subsec:pr_full} for the complete results).
We analyze the results and find that the reason for this phenomenon lies in the asymmetry of the decision criteria. 
The model demands strong evidence to classify a text as AI-generated, typically multiple AI features. 
In contrast, the standards for classifying a text as human-written are looser, as the presence of a single human writing feature, like a colloquial expression or domain-specific accuracy, may lead to a human classification.

Modern high-quality AI-generated texts often contain these human features, causing genuine AI texts to be misclassified as human and lowering recall. Meanwhile, human-written texts rarely display multiple AI features at the same time, giving rise to few false positives and thus high precision.
This suggests a structural bias in the current LLM-based detection methods. AHA, through its adversarial auditing mechanism, can mitigate this bias to some extent, improving recall while maintaining high precision.

\subsection{Does AHA Improve Confidence Calibration over LLM-Judge?}

\begin{figure}[t]
    \centering
    \includegraphics[width=0.95\columnwidth]{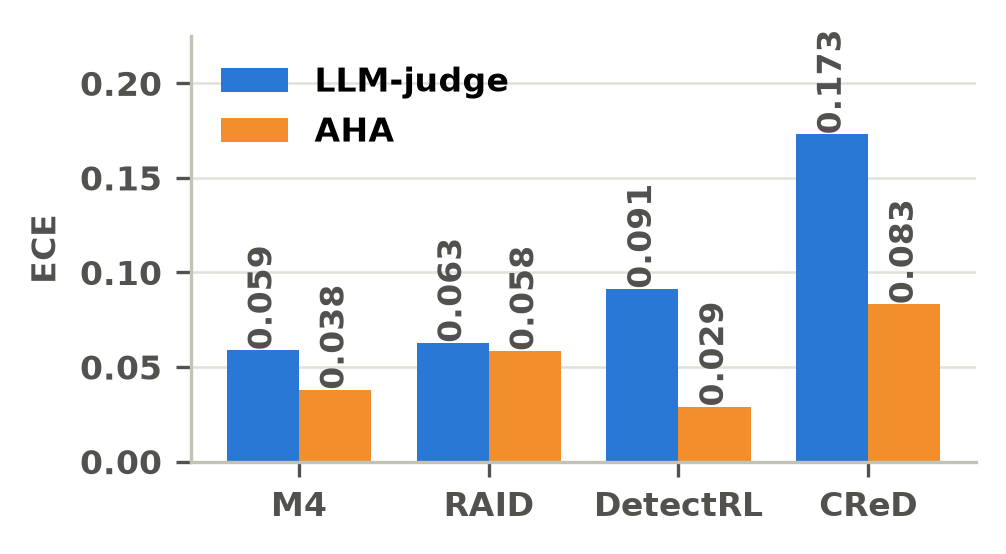}
    \caption{The ECE (lower is better) values of AHA and LLM-Judge across the four benchmarks.}
    \label{fig:ece_compare}
\end{figure}

Expected Calibration Error (ECE) quantifies the gap between model confidence and empirical accuracy, with smaller values indicating better calibration.
Figure~\ref{fig:ece_compare} compares the ECE values of AHA and LLM-Judge across the four benchmarks. We discretize confidence scores into 20 bins for this analysis.
Overall, AHA exhibits consistently lower ECE values than LLM-Judge. This indicates that AHA improves the alignment between confidence and empirical accuracy through its adversarial auditing mechanism, mitigating the tendency of LLM-Judge to be overconfident or overly conservative.

\subsection{Case Study: AHA's Reasoning and User-Friendly Explanation}

Figure~\ref{fig:case_study} shows an example of detection. Both LLM-Judge and Self-Refine misclassify the text, misled by punctuation patterns in the input. 
With the adversarial auditing mechanism in AHA, the Challenger notes the ``pre-printed form'' in the original text. The Auditor then synthesizes all prior analyses, delivering a correct final classification. Each role provides clear reasoning and user-friendly explanations.

\section{Conclusion}

We propose AHA, a multi-agent framework that frames AI-generated text detection as a hypothesis audit process. 
Unlike prior multi-agent methods that revise their conclusions within a fixed prior, AHA submits the initial judgment to structured adversarial review through the Challenger, the Defender, and the Auditor, revising it with textual evidence. 
This design improves detection performance while producing a traceable reasoning chain.
Extensive experiments show that AHA consistently outperforms existing methods and remains robust in cross-lingual and adversarial settings, ranking first in reasoning quality across all four evaluation dimensions. Our analysis attributes this advantage to its dynamic error-correction ability. Further analysis reveals a structural high-precision, low-recall bias in LLM-based detectors, which AHA's adversarial auditing mechanism can mitigate to some extent.

\section*{Limitations}
A limitation of this work is the additional time and cost introduced by the audit pipeline, as the four roles are invoked sequentially to attack and refine the judgment.
Additionally, certain design choices of AHA could be further explored. A dynamic stopping criterion could decide how many auditing stages each input actually needs. The stages could also be grounded in external signals such as statistical detectors or retrieved exemplars for better discriminativeness.

\section*{Ethical Considerations}
This work investigates AI-generated text detection to reduce the misuse of LLMs.
All evaluation datasets are public benchmarks containing no personally identifiable information, and the human evaluation in Appendix~\ref{sec:human_eval} involves only three domain experts rating model explanations on these public texts without collecting sensitive personal data.
We acknowledge two ethical concerns. First, like any detector, our system may falsely label human-written text as AI-generated, potentially inflicting harm in academic and editorial contexts.
Second, the adversarial audit may reward persuasive but incorrect arguments, and disclosing detection mechanisms could enable adversaries to bypass our detector.
For these reasons, we frame AHA as a decision-support tool. Its structured explanations are intended to assist human evaluators, and we recommend deployment with transparency and human oversight.

AI assistants were used only for code debugging and language polishing during manuscript preparation. All scientific content, experimental design, and conclusions were produced by the authors, and all AI-assisted text was reviewed and verified by the authors.

\bibliography{custom}

\appendix

\newenvironment{promptblock}[1]{\par\medskip\noindent\textbf{#1}\nopagebreak\begin{quote}\raggedright}{\end{quote}}

\section{Details of Experimental Setup}

\subsection{Details of Baselines and Implementation}
\label{subsec:baseline_details}

The five LLM-based detection variants are: LLM-Judge~\citep{zheng2023llmasjudging}, which directly employs an LLM as a standalone judge; CoT~\citep{wei2022cot}, which leverages chain-of-thought reasoning with the thinking mode enabled; Self-Refine~\citep{madaan2023selfrefine}, which refines outputs via self-critique and revision; Self-Consistency~\citep{wang2023selfconsistency}, which samples multiple responses and chooses the verdict through a majority vote; and Multi-Agent Debate (MAD)~\citep{han2025d2d}, where two agents hold opposing stances and argue the verdict over fixed rounds before a judge makes the final judgment.

For unsupervised methods, we set the sample size to 10,000 for Fast-DetectGPT. For Lastde, we follow the recommended configuration of $s=4, \epsilon=8, \tau^\prime=15$, with 100 generated samples per detection.
During testing, input texts are truncated to a maximum of 1024 tokens.
All experiments are conducted on two NVIDIA RTX 3090 GPUs with 24 GB VRAM each.
The LLM-based methods are accessed through APIs: GPT-5.1 serves as the backbone, the model-choice ablation additionally uses GPT-4.1-mini, GPT-5.4 and Claude-Sonnet-4.5, and reasoning quality is scored by DeepSeek-V4.1-Flash.

For Self-Consistency, we sample nine judgments at temperature 1.0 and take the majority verdict, setting the number of LLM calls to 9 to match AHA's token usage. 
For MAD, we use two debaters with fixed human/AI stances and one judge, five LLM calls in total. To align the token cost with AHA's, we preserve only the opening and rebuttal stages, after which the judge makes the final judgment.

\subsection{Details of Metrics}
\label{subsec:metrics_details}

Accuracy is the fraction of correct verdicts. Precision and recall are computed with AI-generated text as the positive class, and F1 is their harmonic mean. Unsupervised and supervised methods output continuous detection scores whose scales vary across methods. Following the setting of Binoculars~\citep{hans2024binoculars}, for each method, we pool the scores of the four benchmarks, sweep the threshold, and select the one that maximizes the overall accuracy. This single threshold is then applied to all benchmarks to compute accuracy and F1. LLM-based methods directly output verdicts and require no threshold.

\subsection{Details of Benchmarks}
This section introduces the four benchmarks used in this study.
The domains and source LLMs used by each benchmark are listed in Table~\ref{tab:appendix_benchmark_details}.

\begin{table*}[t]
\centering
\begin{small}
\renewcommand{\arraystretch}{1.2}
\begin{tabularx}{\textwidth}{l>{\raggedright\arraybackslash}X>{\raggedright\arraybackslash}X}
\toprule
\textbf{Benchmarks} & \textbf{Domains} & \textbf{Source LLMs} \\
\midrule
\textbf{M4} & Including Wikipedia, WikiHow, Reddit, arXiv, PeerRead, Baike/Web QA, News, Arabic Wikipedia. & GPT-4, ChatGPT, GPT-3.5, Cohere, Dolly-v2, BLOOMz-176B. \\ \midrule
\textbf{DetectRL} & Academic Abstracts, News Articles, Creative Stories, Social Reviews. & GPT-3.5-Turbo, PaLM-2-bison, Claude-Instant, Llama-2-70B. \\ \midrule
\textbf{RAID} & Abstracts, Books, News, Poetry, Recipes, Reddit, Reviews, Wikipedia, Python Code, Czech News, German News. & Including GPT-2 XL, GPT-3, ChatGPT, GPT-4, Cohere, Mistral-7B, MPT-30B, Llama-2-70B. \\ \midrule
\textbf{C-ReD} & News, Q\&A, Film Review, Composition, Academic Writing, Traditional Chinese News. & GPT-3.5-Turbo, GPT-4o, Gemini-2.5-Flash, Claude-3.5-Haiku, DeepSeek-V3, DeepSeek-R1, Qwen2.5, Qwen3, Doubao-1.5-Pro. \\
\bottomrule
\end{tabularx}
\end{small}
\caption{The comprehensive landscape of evaluation benchmarks, detailing the domains and generative source models of each benchmark.}
\label{tab:appendix_benchmark_details}
\end{table*}

\textbf{M4}~\citep{wang2024m4}. The Multi-generator, Multi-domain, and Multi-lingual dataset is a large-scale benchmark for AI-generated text detection in black-box scenarios. It contains human and AI texts across 7 domains and 7 languages. AI texts are generated by 6 model families, including GPT-4, ChatGPT, and BLOOMz.

\textbf{DetectRL}~\citep{wu2024detectrl}. This benchmark dataset evaluates the reliability of detectors in realistic scenarios by simulating human revisions, prompts, and writing noise. The \textbf{Multi-LLM} setting uses generations from models like GPT-3.5-Turbo, Claude-Instant, and Llama-2-70B to assess model agnosticism, while \textbf{Multi-Domain} spans academic abstracts, news, creative stories, and social reviews.

\textbf{RAID}~\citep{dugan2024raid}. This is a large-scale benchmark for assessing the robustness of detectors across 11 models and 8 domains. It contains 11 types of adversarial attacks, along with 4 different decoding strategies, providing a rigorous environment to test how well detection methods handle realistic modifications.

\textbf{C-ReD}~\citep{qing2026cred}. This is a comprehensive Chinese benchmark for AI-generated text detection, with AI texts derived from real-world prompts to reflect practical application scenarios. It includes 6 domains (news, Q\&A, film reviews, compositions, academic writing, and traditional Chinese news) and covers 9 LLMs from both Chinese and international providers, such as GPT-4o, DeepSeek-R1, Qwen2.5, and Doubao-1.5-Pro, addressing the model diversity and domain coverage gaps in prior Chinese benchmarks.

\subsection{Details of Model Checkpoints}
The open-source checkpoints used by the unsupervised and supervised methods are provided in Table~\ref{tab:appendix_model_details}. All of them can be downloaded from Hugging Face.

\begin{table*}[t]
\centering
\begin{small}
\renewcommand{\arraystretch}{1.2}
\setlength{\tabcolsep}{6pt}
\begin{tabularx}{\textwidth}{lXl}
\toprule
\textbf{Model} & \textbf{Model File} & \textbf{Organization}\\
\midrule
Falcon-7B \citep{penedo2023falcon} & \texttt{tiiuae/falcon-7b} & TII \\
Falcon-7B-Instruct \citep{penedo2023falcon} & \texttt{tiiuae/falcon-7b-instruct} & TII \\
ImBD-inference \citep{chen2025imbd} & \texttt{xyzhu1225/ImBD-inference} & FDU \& WHU \\
ReMoDetect-deberta \citep{lee2024remodetect} & \texttt{hyunseoki/ReMoDetect-deberta} & KAIST \\
Roberta-Base \citep{solaiman2019release} & \texttt{openai-community/roberta-base-openai-detector} & OpenAI \\
\bottomrule
\end{tabularx}
\end{small}
\caption{Details of the checkpoints used by unsupervised and supervised methods.}
\label{tab:appendix_model_details}
\end{table*}

\subsection{Reasoning Quality Assessment}
\label{sec:reasoning_eval}
We evaluate reasoning quality using a judge with DeepSeek-V4.1-Flash as the backbone at temperature 0.
For each sample, a method's final-output explanation is graded 1--5 on four dimensions, each with its own rubric.
We run scoring on samples across four benchmarks, as reported in Table~\ref{tab:reasoning_quality}.
For Self-Consistency, which generates multiple explanations per sample, we select the highest-confidence result from the majority group as its representative explanation for reasoning quality evaluation.

\begin{table*}[t]
\centering
\setlength{\tabcolsep}{6pt}
\renewcommand{\arraystretch}{1.1}
\begin{tabular}{l ccccc}
\toprule
Method & Coherence & Sufficiency & Discriminative & Decisiveness & Avg. \\
\midrule
\textbf{AHA}         & \textbf{3.92} & \textbf{3.73} & \textbf{2.90} & \textbf{3.72} & \textbf{3.57} \\
MAD                  & 3.75 & 2.71 & 2.80 & 3.71 & 3.24 \\
CoT                  & 3.68 & 3.50 & 2.76 & 3.58 & 3.38 \\
Self-Refine          & 3.54 & 2.73 & 2.47 & 3.69 & 3.11 \\
Self-Consistency    & 3.36 & 2.77 & 2.47 & 3.26 & 2.97 \\
LLM-Judge            & 3.26 & 2.34 & 2.32 & 3.20 & 2.78 \\
\bottomrule
\end{tabular}
\caption{Reasoning quality scores (1--5, higher is better) of the LLM-based methods on four criteria: coherence, sufficiency, discriminativeness, and decisiveness. Best results are highlighted in \textbf{bold}.}
\label{tab:reasoning_quality}
\end{table*}

\paragraph{Coherence (Logical Coherence).}
Does the reasoning form a coherent logical chain, with each step naturally following the last, as opposed to listing features and then jumping to a conclusion?
\begin{itemize}
    \item \textbf{1:} No logical chain. The verdict is merely asserted or contradicts the stated evidence; the reasoning is disjointed or self-contradictory.
    \item \textbf{2:} Largely incoherent, with at most one or two connective steps; the conclusion is only weakly tied to the evidence.
    \item \textbf{3:} A recognizable chain is present but has notable gaps or at least one unsupported leap from evidence to verdict.
    \item \textbf{4:} A mostly coherent chain; minor leaps, but each claim generally supports the next.
    \item \textbf{5:} A tight, complete chain: observations ground specific evidence, evidence drives the inference, and the inference yields the verdict, with explicit connective reasoning.
\end{itemize}

\paragraph{Sufficiency (Evidential Sufficiency).}
Does the reasoning cite concrete, locatable textual features (e.g., lexical distribution, syntactic patterns, quoted spans) to justify the verdict, rather than generic claims like ``reads like AI''?
\begin{itemize}
    \item \textbf{1:} Only generic, non-specific assertions.
    \item \textbf{2:} One vague feature, or features stated without being tied to the actual text.
    \item \textbf{3:} A few concrete features, but mostly shallow or insufficient to justify the verdict.
    \item \textbf{4:} Several concrete, text-grounded features that meaningfully support the verdict.
    \item \textbf{5:} Rich, specific, locatable features (with quotes or positions where relevant) that thoroughly substantiate the verdict.
\end{itemize}

\paragraph{Discriminativeness (Discriminative Relevance).}
Do the cited textual features actually discriminate between AI-generated and human-written text, rather than properties that occur in both (formal tone, fluent prose, passive voice)?
\begin{itemize}
    \item \textbf{1:} All cited features are generic, class-agnostic properties.
    \item \textbf{2:} Mostly generic; at most one weakly discriminative observation.
    \item \textbf{3:} Some features have real discriminating power, but the verdict leans on generic or class-agnostic properties.
    \item \textbf{4:} Most load-bearing features are genuinely discriminative, with limited generic padding.
    \item \textbf{5:} Every load-bearing feature is discriminative and tied to class-conditional regularities; generic observations appear as background.
\end{itemize}

\paragraph{Decisiveness (Decisiveness and Calibration).}
Does the reasoning commit to a clear directional judgment while keeping its confidence calibrated to the strength of the evidence, neither overstating evidence nor vacillating on stance?
\begin{itemize}
    \item \textbf{1:} No commitment, or extreme over- or under-confidence mismatched to the evidence.
    \item \textbf{2:} A stance exists, but confidence is poorly calibrated (e.g., very high on weak evidence).
    \item \textbf{3:} Clear stance with rough calibration; some mismatch between confidence and evidence.
    \item \textbf{4:} Clear directional judgment with confidence broadly matching evidence strength.
    \item \textbf{5:} Decisive directional call with confidence tightly matched to evidence strength and explicit reasoning for the calibration.
\end{itemize}

\subsection{Full Precision and Recall Results}
\label{subsec:pr_full}
Table~\ref{tab:pr_comparison_full} reports the precision and recall of the LLM-based methods on each benchmark. The high-precision, low-recall imbalance discussed in Section~\ref{sec:pr_analysis} holds in 19 out of 20 non-AHA benchmark--method entries, with MAD on DetectRL as the only exception.
\begin{table*}[t]
\centering
\small
\setlength{\tabcolsep}{0pt}
\renewcommand{\arraystretch}{1.1}
\begin{tabular*}{\textwidth}{@{\extracolsep{\fill}}l cc cc cc cc cc}
\toprule
\multicolumn{1}{c}{\multirow{2}{*}{Method}} & \multicolumn{2}{c}{M4} & \multicolumn{2}{c}{RAID} & \multicolumn{2}{c}{DetectRL} & \multicolumn{2}{c}{C-ReD} & \multicolumn{2}{c}{Avg.} \\
\cmidrule(lr){2-3}\cmidrule(lr){4-5}\cmidrule(lr){6-7}\cmidrule(lr){8-9}\cmidrule(lr){10-11}
 & Prec. & Rec. & Prec. & Rec. & Prec. & Rec. & Prec. & Rec. & Prec. & Rec. \\
\midrule
LLM-Judge           & 88.33 & 70.67 & 84.50 & 72.67 & 93.08 & 80.67 & 99.00 & 66.00 & 91.23 & 72.50 \\
CoT        & 100.00 & 60.00 & 95.74 & 60.00 & 97.39 & 74.67 & 100.00 & 50.00 & 98.28 & 61.17 \\
Self-Refine         & 91.53 & 72.00 & 85.50 & 74.67 & 91.20 & 76.00 & 90.22 & 55.33 & 89.61 & 69.50 \\
Self-Consistency    & 94.39 & 67.33 & 91.74 & 66.67 & 96.67 & 77.33 & 96.46 & 72.67 & 94.82 & 71.00 \\
MAD            & 95.92 & 62.67 & 89.17 & 71.33 & 85.53 & 86.67 & 95.61 & 72.67 & 91.56 & 73.34 \\
\textbf{AHA} & 91.80 & 74.67 & 86.47 & 76.67 & 89.19 & 88.00 & 90.48 & 88.67 & 89.49 & 82.00 \\
\bottomrule
\end{tabular*}
\caption{Precision and recall (\%) of LLM-based methods across four benchmarks.}
\label{tab:pr_comparison_full}
\end{table*}

\subsection{Sampling Protocol and Cross-Lingual Prompting}
\label{subsec:sampling_prompting}
We randomly sample 300 balanced instances from each benchmark with a fixed random seed of 456. On the Chinese benchmark C-ReD, we use the same English prompts listed in Appendix~\ref{sec:prompt_archive} without translating them into Chinese.

\subsection{Details of Adversarial Attacks}
\label{subsec:attack_details}
The four adversarial attacks drawn from RAID in Section~\ref{subsec:attack_robustness} are constructed as follows.

\textbf{Homoglyph.} Replaceable English letters are substituted with visually identical Unicode characters, such as replacing Latin ``e'' with Cyrillic ``e''.

\textbf{Paraphrase.} The text is rewritten sentence by sentence with DIPPER-11B, a paraphrase model trained for evasion, keeping the original meaning while changing wording and sentence structure.

\textbf{Perplexity Misspelling.} Words that appear in a common misspelling dictionary are ranked by GPT-2 log-likelihood, and only the top 20\% are misspelled, leaving most of the text unchanged.

\textbf{Zero-Width Space.} Invisible U+200B zero-width spaces are densely inserted between characters, which keeps the visible text identical while breaking up the character sequence.

\section{Prompt Archive}
\label{sec:prompt_archive}
\label{appendix:prompts}

Each role of AHA is instantiated by a user prompt. Except for the Initial Judge, a system prompt additionally fixes the role's identity and the context it may access. The \textbf{User:} paragraph carries the per-instance instruction together with the required JSON output schema. The runtime variable placeholders are written as \texttt{\{source\_text\}}.

\begin{promptblock}{Initial Judge:}
\textbf{User:} Analyze the following text and determine whether it is AI-generated or human-written. Text: \texttt{\{source\_text\}}

Respond only with a JSON object: \{``verdict'': ``ai\_generated'' or ``human\_written'', ``confidence'': 0.0 to 1.0, ``analysis'': ``Briefly describe 2-3 specific textual features as evidence and explain your analysis about the text'' \}
\end{promptblock}

\begin{promptblock}{Challenger:}
\textbf{System:} You are an adversarial challenger for AI text detection. Your task is to present a complete alternative assessment when the initial judgment may be wrong. Text: \texttt{\{source\_text\}}

\textbf{User:} The Initial Judge gave this judgment: \texttt{\{initial\_judge\_output\}}

Present your strongest alternative assessment: set `target\_verdict' to it and cite at least one quoted span from the text that the Initial Judge missed or misinterpreted. An assessment without a specific quote is invalid.

Respond with a JSON object: \{``challenge'': ``Your complete alternative assessment with text-grounded evidence'', ``target\_verdict'': ``ai\_generated'' or ``human\_written'', ``confidence'': 0.0 to 1.0 \}
\end{promptblock}

\begin{promptblock}{Defender:}
\textbf{System:} You are a defender in an AI text detection audit process. Your role is to respond to the Challenger's critique and determine whether the initial judgment still stands, needs qualification, or should be revised. Text:
\texttt{\{source\_text\}}

\textbf{User:} The Initial Judge gave this judgment: \texttt{\{initial\_judge\_output\}}

The Challenger argued: \texttt{\{challenger\_output\}}

Defend the Initial Judge's verdict as its advocate: rebut each Challenger point with specific textual evidence, conceding where the challenge shows that the Initial Judge misread a passage.

\begin{itemize}
\item qualified=false (default): the initial verdict holds.
\item qualified=true: only if a specific misreading materially undermines it, and you MUST then set revised\_verdict to your committed alternative.
\end{itemize}

Respond with a JSON object: \{``defense'': ``Your response to the challenge, both defending and addressing concerns'', ``qualified'': true or false, ``revised\_verdict'': ``ai\_generated'' or ``human\_written'', ``confidence'': 0.0 to 1.0 \}
\end{promptblock}

\begin{promptblock}{Auditor:}
\textbf{System:} You are the final auditor in an AI text detection audit. Your task is to analyze the original text, compare the evidence from both sides and reach the final verdict. The text under evaluation is: \texttt{\{source\_text\}}

\textbf{User:} Review the audit record.

Initial Judge: \texttt{\{initial\_judge\_output\}}

Challenger: \texttt{\{challenger\_output\}}

Defender: \texttt{\{defender\_output\}}

Follow the instructions below to reach your verdict:
\begin{enumerate}
\item Before comparing arguments, identify 1-2 diagnostic textual features from the original text.
\item The Initial Judge's verdict stands unless a specific quoted span supports the alternative.
\item If the Defender set revised\_verdict, the verdict should change; if qualified=true but revised\_verdict is blank, treat it as neutral, unresolved doubt.
\end{enumerate}

Respond with a JSON object: \{``accept\_initial'': true or false, ``verdict'': ``ai\_generated'' or ``human\_written'', ``confidence'': 0.0 to 1.0, ``reason'': ``Your reasoning for the final verdict''\}
\end{promptblock}

\section{Extra Computational Cost}

\begin{table}[htbp]
\centering
\begin{small}
\renewcommand{\arraystretch}{1.2}
\begin{tabular}{lcc}
\toprule
\textbf{Method} & \textbf{Calls} & \textbf{Cost} \\
\midrule
LLM-Judge        & 1  & 1.00$\times$ \\
CoT              & 1  & 1.35$\times$ \\
Self-Refine      & 3  & 3.57$\times$ \\
Self-Consistency & 9  & 8.63$\times$ \\
MAD              & 5  & 8.22$\times$ \\
\textbf{AHA}     & 4  & 8.28$\times$ \\
\bottomrule
\end{tabular}
\end{small}
\caption{Computational cost of the LLM-based methods. The prompt and completion tokens are both included.}
\label{tab:appendix_comp_cost}
\end{table}

We measure the computational cost of the LLM-based methods by the total number of tokens consumed per sample, counting both prompt and completion tokens. 
As shown in Table~\ref{tab:appendix_comp_cost}, CoT and Self-Refine incur modest token overhead. AHA consumes 8.28\(\times\) the tokens of LLM-Judge. Self-Consistency and MAD are configured to match AHA's budget for fair comparison. The overhead of AHA is acceptable given its large gains in detection, reasoning quality and dynamic error correction.

\section{Auditing Process}
\begin{figure*}[t]
	\centering
	\includegraphics[width=0.90\textwidth]{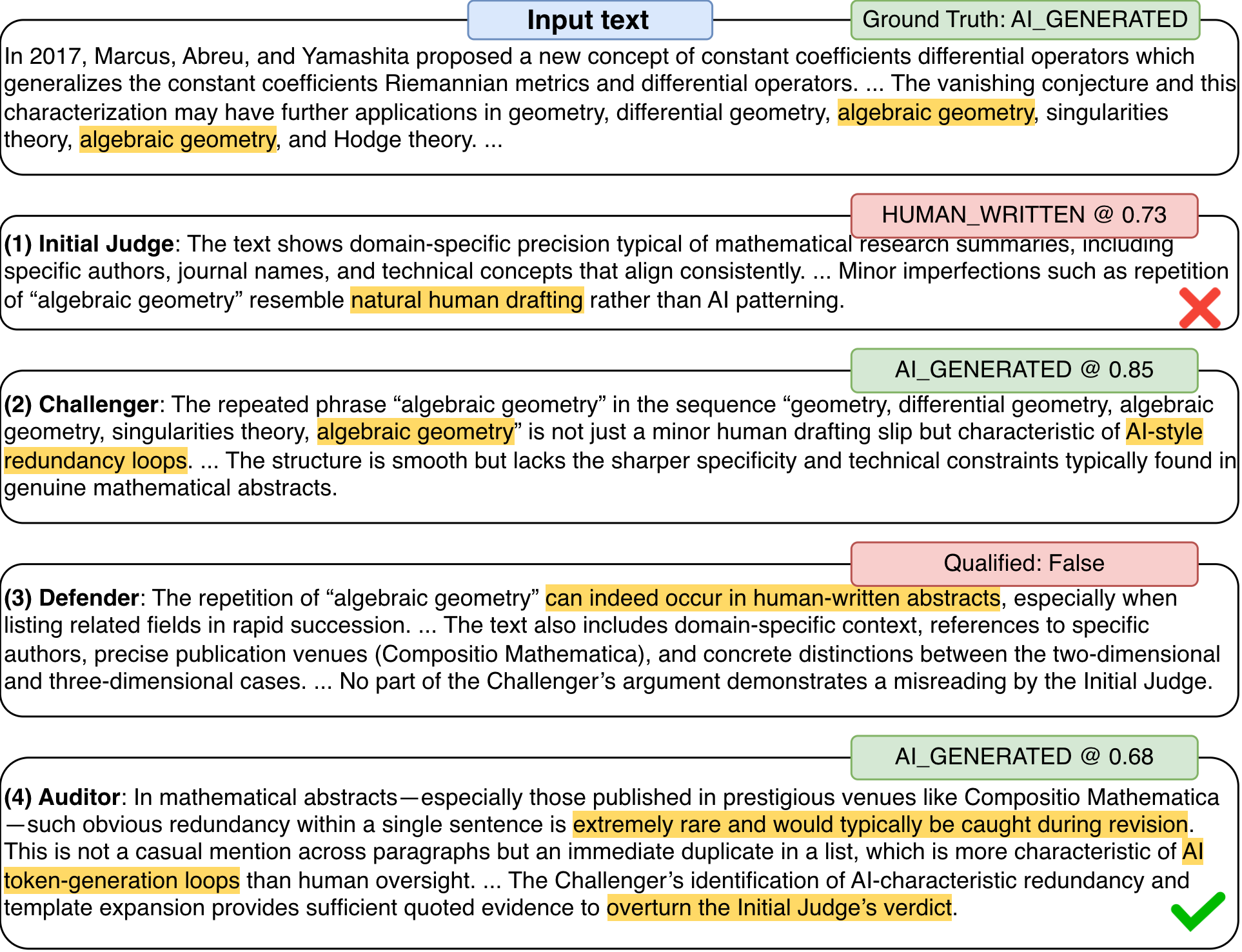}
	\caption{A typical audit process of AHA. \texttt{LABEL @ confidence} indicates the verdict and corresponding confidence score produced by each agent. The Defender's \texttt{Qualified: False} output is provided to the Auditor. Yellow highlights denote citations of the input text or key argumentative steps.}
	\label{fig:appendix_auditing_process}
\end{figure*}

Figure~\ref{fig:appendix_auditing_process} presents the audit process of an AI-generated mathematical abstract that is initially misjudged as human-written. 
The Initial Judge, convinced by the domain-specific precision of the text, interprets the repeated phrase ``algebraic geometry'' in the field listing as a natural human drafting imperfection and assigns a verdict of human-written with a confidence of 0.73. 
However, the Challenger identifies this repetition as a characteristic AI-style redundancy loop. 
Although the Defender argues that such repetition can also occur in human-written abstracts, the Auditor delivers a more precise analysis: in mathematical abstracts published in prestigious venues such as \textit{Compositio Mathematica}, a duplicated entry within a single list would be caught during revision, making it more characteristic of AI token-generation loops than of human oversight. The initial verdict is therefore overturned to AI-generated. 
This case demonstrates how our multi-stage audit recovers AI artifacts that a single-pass judgment tends to rationalize as human imperfections.

\section{Additional Experiments and Analyses}
\label{sec:additional_experiments}

\subsection{Statistical Significance and Confidence Intervals}
\label{subsec:mcnemar_test}

\begin{table}[htbp]
\centering
\small
\setlength{\tabcolsep}{5pt}
\renewcommand{\arraystretch}{1.1}
\begin{tabular}{l c c}
\toprule
Method & Acc. [95\% CI] & McNemar $p$ \\
\midrule
\textbf{AHA}     & \textbf{86.2 [84.2, 87.9]} & -- \\
\midrule
Self-Consistency & 83.6 [81.5, 85.7] & $8.8 \times 10^{-3}$ \\
MAD              & 83.0 [80.9, 85.1] & $2.5 \times 10^{-3}$ \\
LLM-Judge        & 82.6 [80.6, 84.7] & $5.3 \times 10^{-4}$ \\
Self-Refine      & 80.6 [78.3, 82.8] & $2.1 \times 10^{-6}$ \\
CoT              & 80.0 [77.8, 82.3] & $2.1 \times 10^{-7}$ \\
\midrule
Binoculars       & 76.6 [74.1, 78.9] & $4.2 \times 10^{-10}$ \\
DNA-DetectLLM    & 75.4 [72.9, 77.9] & $1.3 \times 10^{-12}$ \\
Fast-DetectGPT   & 75.2 [72.8, 77.7] & $2.5 \times 10^{-12}$ \\
Lastde           & 71.3 [68.7, 73.7] & $< 10^{-15}$ \\
\midrule
ImBD             & 70.5 [68.1, 72.9] & $< 10^{-15}$ \\
ReMoDetect       & 65.8 [63.0, 68.7] & $< 10^{-15}$ \\
OpenAI-D         & 64.9 [62.3, 67.7] & $< 10^{-15}$ \\
\bottomrule
\end{tabular}
\caption{Pooled accuracy (\%) with 95\% confidence intervals and paired McNemar's test $p$-values comparing AHA against each baseline across all 1,200 instances from the four benchmarks. AHA significantly outperforms all baselines at $\alpha = 0.01$.}
\label{tab:appendix_mcnemar}
\end{table}

To test whether the accuracy gains of AHA over the baselines are statistically significant, we run paired McNemar's tests across all 1,200 pooled instances from the four benchmarks. For each baseline, we build a paired $2\times 2$ contingency table from the per-instance correctness records of AHA and that baseline. Table~\ref{tab:appendix_mcnemar} reports the pooled accuracies, 95\% confidence intervals, and $p$-values. AHA outperforms every baseline at $\alpha = 0.01$, with $p = 8.8 \times 10^{-3}$ against Self-Consistency, $p = 2.5 \times 10^{-3}$ against MAD, and $p = 5.3 \times 10^{-4}$ against LLM-Judge.

\subsection{Per-Benchmark Threshold Analysis on C-ReD}
\label{subsec:cred_threshold}

\begin{table}[htbp]
\centering
\small
\setlength{\tabcolsep}{7pt}
\renewcommand{\arraystretch}{1.1}
\begin{tabular}{l cc}
\toprule
Method & Acc. & F1 \\
\midrule
Fast-DetectGPT   & 69.00 & 63.24 \\
Lastde           & 73.00 & 68.24 \\
Binoculars       & 76.00 & 72.73 \\
DNA-DetectLLM    & 73.33 & 74.52 \\
\midrule
OpenAI-D         & 55.67 & 62.54 \\
ImBD             & 66.67 & 62.69 \\
ReMoDetect       & 83.00 & 82.11 \\
\midrule
LLM-Judge        & 82.67 & 79.20 \\
CoT              & 75.00 & 66.67 \\
Self-Refine      & 74.33 & 68.60 \\
Self-Consistency & 85.00 & 82.89 \\
MAD              & 84.67 & 82.58 \\
\textbf{AHA}     & \textbf{89.67} & \textbf{89.56} \\
\bottomrule
\end{tabular}
\caption{Detection results (accuracy (\%) and F1 (\%)) on C-ReD when non-LLM baselines use the optimal accuracy threshold tuned specifically on C-ReD. LLM-based methods require no threshold. Best results are highlighted in \textbf{bold}.}
\label{tab:appendix_cred_threshold}
\end{table}

In Table~\ref{tab:main_results}, score-based baselines use a single threshold chosen to maximize pooled accuracy across the four benchmarks. Using one shared threshold reflects deployment settings where a detector cannot be retuned for each target domain, and avoids giving score-based baselines a per-dataset tuning advantage over threshold-free LLM detectors.

To check whether the gap on the Chinese benchmark C-ReD comes from this shared threshold, we retune each non-LLM baseline to maximize accuracy directly on C-ReD. Table~\ref{tab:appendix_cred_threshold} reports the resulting scores. Several score-based methods improve under C-ReD-specific tuning. Even with per-benchmark tuning, AHA still leads with 89.67\% accuracy and 89.56\% F1.

\subsection{Transferability to More Open-Source Models}
\label{subsec:deepseek_transfer}

\begin{table}[htbp]
\centering
\small
\setlength{\tabcolsep}{3.5pt}
\renewcommand{\arraystretch}{1.1}
\begin{tabular}{l ccccc}
\toprule
Method & M4 & RAID & DetectRL & C-ReD & Avg. \\
\midrule
LLM-Judge    & 82.00 & 70.00 & 91.33 & 94.00 & 84.33 \\
\textbf{AHA} & \textbf{85.00} & \textbf{74.00} & \textbf{93.33} & \textbf{98.00} & \textbf{87.58} \\
\bottomrule
\end{tabular}
\caption{Accuracy (\%) comparison between LLM-Judge and AHA using DeepSeek-V4.1-Flash (\texttt{deepseek-v4.1-flash-1017}) as the backbone across the four benchmarks. Best results are highlighted in \textbf{bold}.}
\label{tab:appendix_deepseek_transfer}
\end{table}

In addition to the Qwen models, we evaluate AHA with DeepSeek-V4.1-Flash (\texttt{deepseek-v4.1-flash-1017}) as the backbone and compare it with LLM-Judge across all four benchmarks. As shown in Table~\ref{tab:appendix_deepseek_transfer}, AHA outperforms LLM-Judge on every benchmark, raising average accuracy from 84.33\% to 87.58\%.

\subsection{Performance by Generator Family and Text Length}
\label{subsec:generator_length}

\begin{table}[htbp]
\centering
\small
\setlength{\tabcolsep}{0pt}
\renewcommand{\arraystretch}{1.1}
\begin{tabular*}{\columnwidth}{@{\extracolsep{\fill}}l ccccc}
\toprule
\multirow{2}{*}{Method} & GPT & Gemini & Llama & Claude & Qwen \\
 & (199) & (73) & (61) & (39) & (28) \\
\midrule
\textbf{AHA}     & \textbf{80.90} & \textbf{80.80} & 86.90 & \textbf{94.90} & \textbf{85.70} \\
MAD              & 73.90 & 74.00 & \textbf{88.50} & 79.50 & 50.00 \\
Self-Consistency & 75.40 & 71.20 & 83.60 & 76.90 & 60.70 \\
LLM-Judge        & 72.40 & 72.60 & 77.00 & 76.90 & 53.60 \\
CoT              & 65.80 & 56.20 & 77.00 & 61.50 & 32.10 \\
Self-Refine      & 69.80 & 69.90 & 77.00 & 51.30 & 28.60 \\
\bottomrule
\end{tabular*}
\caption{Detection rate (\%) on AI-generated texts broken down by generator model family (sample counts in parentheses). Best results per family are highlighted in \textbf{bold}.}
\label{tab:appendix_generator_family}
\end{table}

We also break down detection performance by generator family and text length. Table~\ref{tab:appendix_generator_family} reports the detection rate on AI-generated texts across five major model families: GPT, Gemini, Llama, Claude, and Qwen. AHA ranks first on four of the five model families (all except Llama). Table~\ref{tab:appendix_text_length} reports accuracy on shorter texts between 100 and 300 tokens across three length intervals: 100 to 167, 167 to 233, and 233 to 300 tokens. AHA achieves the highest accuracy in all three intervals.

\begin{table}[htbp]
\centering
\small
\setlength{\tabcolsep}{4pt}
\renewcommand{\arraystretch}{1.1}
\begin{tabular}{l ccc}
\toprule
\multirow{2}{*}{Method} & 100--167 & 167--233 & 233--300 \\
 & ($n=132$) & ($n=183$) & ($n=185$) \\
\midrule
\textbf{AHA}   & \textbf{75.8} & \textbf{84.2} & \textbf{87.6} \\
LLM-Judge      & 68.2 & 77.0 & 82.7 \\
CoT            & 63.6 & 76.0 & 79.5 \\
Self-Refine    & 65.9 & 76.0 & 80.5 \\
\midrule
Fast-DetectGPT & 62.9 & 70.5 & 78.4 \\
Lastde         & 54.5 & 67.2 & 78.9 \\
Binoculars     & 68.2 & 68.9 & 77.3 \\
DNA-DetectLLM  & 67.4 & 73.8 & 77.3 \\
\midrule
OpenAI-D       & 62.1 & 58.5 & 70.3 \\
ImBD           & 63.6 & 66.7 & 80.5 \\
ReMoDetect     & 59.8 & 74.9 & 70.8 \\
\bottomrule
\end{tabular}
\caption{Detection accuracy (\%) on shorter texts (100--300 tokens) partitioned into three length intervals. Best results per interval are highlighted in \textbf{bold}.}
\label{tab:appendix_text_length}
\end{table}

\section{Human Evaluation and Multi-Judge Interpretability Validation}
\label{sec:human_eval}

\begin{table}[htbp]
\centering
\small
\setlength{\tabcolsep}{5pt}
\renewcommand{\arraystretch}{1.1}
\begin{tabular}{l ccc}
\toprule
Grader & \textbf{AHA} & MAD & LLM-Judge \\
\midrule
Expert 1            & \textbf{3.54} & 3.13 & 2.86 \\
Expert 2            & \textbf{3.73} & 3.33 & 3.01 \\
Expert 3            & \textbf{3.20} & 2.91 & 2.57 \\
\midrule
Qwen-4-Max          & \textbf{3.33} & 3.10 & 2.53 \\
DeepSeek-V4.1-Flash & \textbf{3.57} & 3.24 & 2.78 \\
\bottomrule
\end{tabular}
\caption{Blind four-dimensional interpretability rubric scores (1--5, higher is better) on 100 randomly sampled trajectories evaluated by three human experts and two independent LLM judges. Best results per grader are highlighted in \textbf{bold}.}
\label{tab:appendix_human_interp}
\end{table}

Because the automated scoring in Appendix~\ref{sec:reasoning_eval} relies on a single LLM judge, we also invite three human experts to evaluate 100 randomly sampled outputs from AHA, MAD, and LLM-Judge in a blind setting. Each expert scores every output on two criteria. The first is the same 1--5 four-dimensional reasoning rubric used in Appendix~\ref{sec:reasoning_eval}, and the second is a 1--5 user-friendliness scale measuring how helpful the explanation is for understanding why a text is AI-generated or human-written, where 1 means not helpful at all and 5 means very helpful. For the four-dimensional rubric, we also include Qwen-4-Max as a second LLM judge.

\begin{table}[htbp]
\centering
\small
\setlength{\tabcolsep}{5pt}
\renewcommand{\arraystretch}{1.1}
\begin{tabular}{l ccc}
\toprule
Grader & \textbf{AHA} & MAD & LLM-Judge \\
\midrule
Expert 1 & \textbf{3.64} & 3.32 & 3.34 \\
Expert 2 & \textbf{3.86} & 3.45 & 3.31 \\
Expert 3 & \textbf{3.37} & 3.11 & 3.18 \\
\bottomrule
\end{tabular}
\caption{Blind user-friendliness scores (1--5, higher is better) rated by three human experts on 100 randomly sampled outputs. Best results per expert are highlighted in \textbf{bold}.}
\label{tab:appendix_human_friendly}
\end{table}

Tables~\ref{tab:appendix_human_interp} and~\ref{tab:appendix_human_friendly} summarize the scores. AHA receives the highest average score from all three experts and both LLM judges on interpretability, and from all three experts on user-friendliness. On the four-dimensional rubric, quadratic weighted Cohen's $\kappa$ averages $0.69$ across pairs of human experts, $0.52$ between DeepSeek-V4.1-Flash and the experts, $0.58$ between Qwen-4-Max and the experts, and $0.73$ between the two LLM judges. The ranking across methods therefore holds under both human annotation and an alternative judge model. On user-friendliness, the average pairwise quadratic weighted Cohen's $\kappa$ among the three experts is $0.65$.

\end{document}